\documentclass[11pt]{article}

\usepackage[preprint]{acl}
\usepackage{times}
\usepackage{latexsym}
\usepackage[T1]{fontenc}
\usepackage[utf8]{inputenc}
\usepackage{microtype}
\usepackage{inconsolata}
\usepackage{amsmath}
\usepackage{amssymb}
\usepackage{amsthm}
\usepackage{booktabs}
\usepackage{graphicx}
\usepackage{xcolor}
\usepackage{enumitem}
\usepackage{xspace}
\usepackage{tikz}
\usetikzlibrary{arrows.meta,calc,positioning}
\usepackage{algorithm}
\usepackage{algpseudocode}

\newtheorem{proposition}{Proposition}
\newcommand{\method}{\textsc{Tilt}\xspace}

\title{Averages Hide Needles: Tilted Chunk Summaries with Exact Outliers for
Long-Context Attention}

\author{
Jianping Hao$^{1}$,
Ming Song$^{1}$,
Qin Wang$^{1}$,
Si Lin$^{2}$,
Jian Sun$^{1}$\\
$^{1}$School of Artificial Intelligence, Capital University of Economics and Business\\
$^{2}$School of Computer Science and Technology, Beijing Institute of Technology
}

\begin{document}
\maketitle

\begin{abstract}
Hierarchical sparse attention computes a few chunks exactly and discards
the rest, so a routing miss removes evidence.
Representing each skipped chunk by its mean key and value keeps it visible,
but a mean is a poor summary: it underestimates the chunk's attention mass,
because the exponential of an average is smaller than the average of
exponentials, and it absorbs the rare outlier key that often carries the
answer.  We present \method, which replaces mean summaries with
\emph{tilted} summaries from the Gaussian moment-generating function: a low-rank key covariance corrects the mass, and the key--value
cross-covariance corrects the value, both in closed form and per query.  The
few keys that lie farthest from each chunk's mean are kept as exact
outliers, which also tightens a computable bracket on every summary.  One online
softmax combines all terms, and a decomposable error bound selects chunks to
refine.  During
decoding, cold chunks release their tokens but stay in attention through
their summaries.  At a 12.5\% exact-token budget, \method is the
best sparse method on LongBench and RULER for Llama-3.1-8B and Qwen2.5-3B
and on needle retrieval, improving RULER-48K by 2.6 points over DHSA at a
lower speedup ($1.42\times$ versus $1.74\times$); mean summaries fall below
DHSA.
\end{abstract}

\section{Introduction}

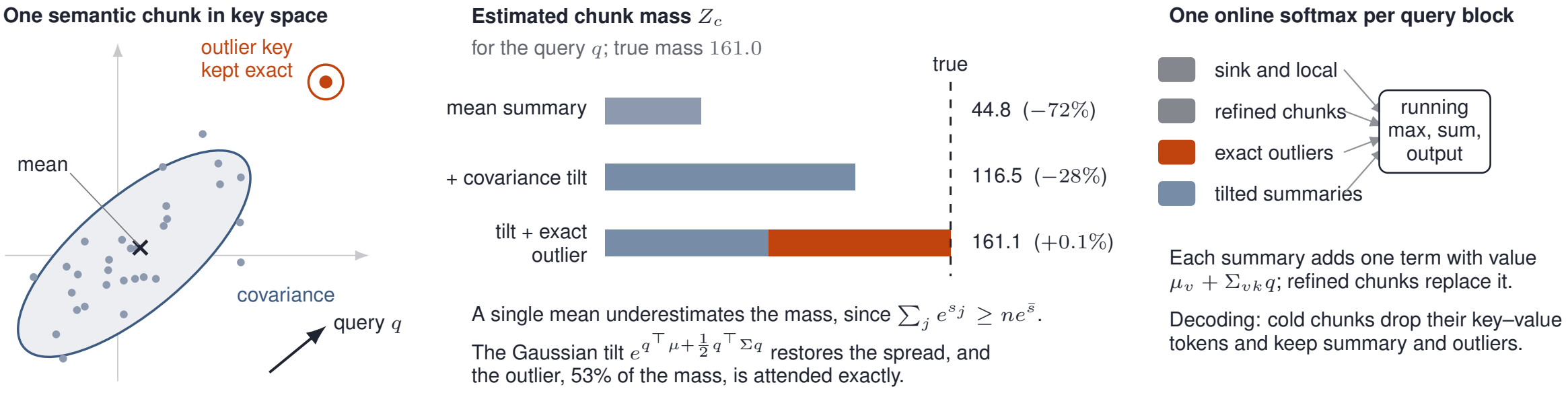
\begin{figure*}[t]
\centering
\resizebox{\textwidth}{!}{% Key-space scatter + estimate bars overview of TILT.
% Requires: tikz (arrows.meta, calc, positioning), xcolor, amsmath.
\definecolor{tNavy}{HTML}{3D5A80}
\definecolor{tRust}{HTML}{C1440E}
\definecolor{tGray}{HTML}{8D99AE}
\definecolor{tInk}{HTML}{1F2430}
\def\ftiny{\fontsize{7}{8}\selectfont}
\begin{tikzpicture}[
  font=\sffamily\scriptsize,
  >=Latex,
  head/.style={anchor=west, text=tInk, font=\sffamily\scriptsize\bfseries},
  note/.style={text=tInk!70, font=\sffamily\ftiny, align=center},
]
% ------------------------------------------------ key space
\begin{scope}[x=1.05cm, y=1.05cm]
\node[head] at (-1.45,2.75) {One semantic chunk in key space};
\draw[tInk!25, line width=0.4pt, ->] (-1.3,0) -- (2.9,0);
\draw[tInk!25, line width=0.4pt, ->] (0,-1.45) -- (0,2.45);
% covariance ellipse of the regular keys (2 s.d.)
\fill[tNavy!10, rotate around={40.4:(0.19,0.02)}] (0.19,0.02) ellipse (1.67 and 0.65);
\draw[tNavy, line width=0.8pt, rotate around={40.4:(0.19,0.02)}]
  (0.19,0.02) ellipse (1.67 and 0.65);
% regular keys
\foreach \x/\y in {-0.10/-0.05, 0.53/0.34, -0.38/0.16, 0.98/1.40, 1.18/0.82,
  0.15/0.08, 0.20/-0.27, -0.13/-0.34, -0.11/-0.17, 0.44/-0.27, 0.07/-0.68,
  0.56/0.57, 0.22/0.08, 1.16/1.06, -0.71/-0.91, -0.59/-0.13, -0.38/-0.59,
  0.30/-0.25, 1.42/-0.08, -0.97/-0.25, 0.57/0.42, 0.52/1.02, -0.63/-1.19,
  0.07/-0.29, 1.42/0.90, 1.41/0.38, -0.47/-0.63, -0.53/-0.43, -0.46/-0.22,
  0.05/0.18}
  \fill[tGray] (\x,\y) circle (0.045);
% mean of all keys
\draw[tInk, line width=1.1pt] (0.26-0.08,0.09-0.08) -- (0.26+0.08,0.09+0.08)
  (0.26-0.08,0.09+0.08) -- (0.26+0.08,0.09-0.08);
\draw[tInk!60, line width=0.4pt] (0.24,0.12) -- (-0.55,0.95);
\node[note, text=tInk, anchor=south east, inner sep=1pt] at (-0.53,0.93) {mean};
% needle
\fill[tRust] (2.4,2.0) circle (0.075);
\draw[tRust, line width=0.8pt] (2.4,2.0) circle (0.2);
\node[note, text=tRust, anchor=east, align=right] at (2.15,2.25)
  {outlier key\\kept exact};
% query direction
\draw[->, tInk, line width=0.9pt] (1.75,-1.35) -- ++(0.66,0.54)
  node[pos=1, anchor=west, note, text=tInk, inner sep=2pt] {query $q$};
\node[note, text=tNavy, anchor=west] at (1.25,-0.45) {covariance};
\end{scope}

% ------------------------------------------------ estimates
\def\xo{5.9}
\def\sc{0.026}   % cm per unit of mass
\node[head] at (4.15,2.89) {Estimated chunk mass $Z_c$};
\node[note, anchor=west] at (4.15,2.5) {for the query $q$; true mass $161.0$};
\newcommand{\mbar}[5]{% y, value, color, label, error
  \node[note, text=tInk, anchor=east, align=right] at (\xo-0.08,#1) {#4};
  \fill[#3] (\xo,#1-0.16) rectangle ({\xo+#2*\sc},#1+0.16);
  \node[note, text=tInk, anchor=west] at ({\xo+161.0*\sc+0.12},#1) {#2\ \ (#5)};}
\mbar{1.75}{44.8}{tGray}{mean summary}{$-72\%$}
\mbar{0.95}{116.5}{tNavy!70}{+ covariance tilt}{$-28\%$}
\fill[tNavy!70] (\xo,0.15-0.16) rectangle ({\xo+76.4*\sc},0.15+0.16);
\fill[tRust] ({\xo+76.4*\sc},0.15-0.16) rectangle ({\xo+161.1*\sc},0.15+0.16);
\node[note, text=tInk, anchor=east, align=right] at (\xo-0.08,0.15)
  {tilt + exact\\outlier};
\node[note, text=tInk, anchor=west] at ({\xo+161.0*\sc+0.12},0.15) {161.1\ \ ($+0.1\%$)};
\draw[tInk, dashed, line width=0.7pt] ({\xo+161.0*\sc},2.1) -- ({\xo+161.0*\sc},-0.25);
\node[note, text=tInk, anchor=south] at ({\xo+161.0*\sc},2.1) {true};
\node[note, anchor=north west, align=left, text=tInk] at (4.15,-0.45)
  {A single mean underestimates the mass, since $\sum_j e^{s_j}\geq ne^{\bar s}$.\\
   The Gaussian tilt $e^{q^\top\mu+\frac12 q^\top\Sigma q}$ restores the spread, and\\
   the outlier, 53\% of the mass, is attended exactly.};

% ------------------------------------------------ execution
\def\xe{12.6}
\node[head] at (\xe,2.89) {One online softmax per query block};
\foreach \i/\lab/\col in {0/sink and local/tInk!55, 1/refined chunks/tInk!55,
  2/exact outliers/tRust, 3/tilted summaries/tNavy!70} {
  \fill[\col, rounded corners=1.5pt] (\xe,{2.25-0.5*\i-0.15}) rectangle
    ({\xe+0.45},{2.25-0.5*\i+0.15});
  \node[note, anchor=west, text=tInk] at ({\xe+0.55},{2.25-0.5*\i}) {\lab};
  \draw[->, tInk!50, line width=0.5pt] ({\xe+2.25},{2.25-0.5*\i}) --
    ({\xe+2.75},{1.68-0.12*\i});
}
\node[draw=tInk, line width=0.6pt, rounded corners=3pt, align=center,
  font=\sffamily\ftiny, text=tInk, fill=white, inner sep=3pt] at ({\xe+3.35},1.5)
  {running\\max, sum,\\output};
\node[note, anchor=north west, align=left, text=tInk] at (\xe,0.2)
  {Each summary adds one term with value\\
   $\mu_v+\Sigma_{vk}q$; refined chunks replace it.};
\node[note, anchor=north west, align=left, text=tInk] at (\xe,-0.55)
  {Decoding: cold chunks drop their key--value\\
   tokens and keep summary and outliers.};
\end{tikzpicture}}
\caption{Overview of \method on a toy chunk of 31 two-dimensional keys
(Appendix~\ref{app:example}).  \textbf{Left:} thirty regular keys and one
outlier key aligned with the query.  \textbf{Middle:} estimates of the chunk's
attention mass for the query.  A mean summary recovers only 28\% of the true
mass; the covariance tilt closes much of the gap but is distorted by the
outlier; keeping the outlier exact and tilting the remaining keys recovers
the mass to within 0.1\%.  \textbf{Right:} sink and local tiles, refined
chunks, exact outliers, and tilted summaries enter the same online softmax;
during decoding, cold chunks drop their key--value tokens and keep only their
summary and outliers.}
\label{fig:overview}
\end{figure*}

Long-context inference spends most of its prefill time in attention, and on
memory-constrained hardware the key--value cache further limits how much
context fits.  Exact kernels such as FlashAttention
\citep{dao2022flashattention,dao2024flashattention2} reduce memory traffic
but not the quadratic arithmetic.  Dynamic sparse attention reduces the
arithmetic by computing only selected query--key pairs: MInference and
block-sparse attention select structured patterns or blocks
\citep{jiang2024minference,hanlab2024blocksparse}, and DHSA routes each query
block to content-aware chunks found by a learned boundary predictor
\citep{xionglong}.

These methods make a hard decision: a chunk is either computed exactly or
assigned zero attention.  A routing miss therefore removes evidence entirely,
and the softmax renormalizes over the selected keys as if the rest did not
exist.  A natural remedy keeps skipped chunks visible through a cheap
summary, the mean key and mean value, attended as a single pseudo-token
weighted by the chunk size.  Approximations of this kind underlie
hierarchical and compressed attention
\citep{zhu2021htransformer,yuan2025nsa}.

A mean, however, is a poor summary of a chunk under softmax attention, for
two reasons.  First, it underestimates the chunk's mass: by Jensen's
inequality, $\sum_je^{s_j}\geq ne^{\bar s}$, and the gap grows with the
spread of the scores, so every summarized chunk is systematically
under-weighted.  Second, it absorbs outliers.  The key that answers a query,
a needle, a definition, or a variable binding, is often the one that lies
farthest from the chunk's average, and averaging moves it to the center
of the chunk, where it scores like everything else.

We present \method, which fixes both failures in closed form
(Figure~\ref{fig:overview}).  If the keys and values of a chunk were jointly
Gaussian, the exponentially weighted mass and value would follow exactly from
the Gaussian moment-generating function: the covariance of the keys
\emph{tilts} the mass upward, and the cross-covariance of keys and values
tilts the value toward keys aligned with the query.  \method stores a
low-rank version of these moments per chunk and evaluates them per query at
a cost linear in the rank.  Because real chunks are not Gaussian, \method
keeps the few keys farthest from each chunk's mean as exact outliers, which
both captures the needles and shrinks the radius of the remaining keys, and
it clips every tilted estimate to a bracket that holds for any chunk.  The
resulting terms enter one online softmax together with exact tiles, and a
decomposable bound on the output error ranks chunks for exact refinement.
During decoding, the same summaries let chunks that are rarely refined
release their key--value tokens while remaining in attention.

At the same 12.5\% exact-token budget, \method is the most accurate sparse
method on LongBench and RULER for Llama-3.1-8B and Qwen2.5-3B, improves on
DHSA at every RULER length from 4K to 48K, and retrieves 99.4\% of needles at
100K tokens.  Mean summaries, by contrast, fall below simply dropping the
chunks, consistent with the bias of first-order summaries that the tilt
corrects.  Evaluating summaries makes \method slower than DHSA,
$1.42\times$ against $1.74\times$ over dense attention.  Measured directly,
tilted summaries with two outliers cut the mass bias of mean summaries from
$-24\%$ to $-1\%$, and during decoding at 128K tokens, summary-backed
eviction raises throughput to $1.6$--$3.1\times$ that of Quest while keeping
PG19 perplexity within 0.19 of exact offloading.

Our contributions are:
\begin{itemize}[leftmargin=*,nosep]
  \item \textbf{Tilted chunk summaries:} closed-form, per-query corrections of
  chunk mass and value from low-rank key covariance and key--value
  cross-covariance, exact for Gaussian chunks.
  \item \textbf{Exact outliers and clipping:} a per-chunk set of exact outlier
  keys and a bracket that bounds every summary's mass for any chunk, which
  makes the approximation safe where the Gaussian model fails.
  \item \textbf{Error-guided hybrid attention:} one online softmax over exact
  tiles, outliers, and summaries, with refinement guided by an output-error
  bound that decomposes over chunks.
  \item \textbf{Summary-backed eviction:} a decoding cache in which cold chunks
  keep only their summaries and outliers, reducing cache memory without
  removing them from attention.
\end{itemize}

\section{Preliminaries}
\label{sec:prelim}

\paragraph{Attention.}
For a query $q$ and causal keys and values $\{(k_j,v_j)\}$, the scores are
$s_j=q^\top k_j/\sqrt d$ and the output is $o=\sum_je^{s_j}v_j/\sum_je^{s_j}$.
For a key set $C$, write the chunk mass $Z_C=\sum_{j\in C}e^{s_j}$ and the
chunk value $\bar o_C=\sum_{j\in C}e^{s_j}v_j/Z_C$, the attention-weighted
mean of the chunk's values.  The output is then a convex combination of chunk
values with weights proportional to chunk masses.

\paragraph{Hard and summarized selection.}
Hierarchical sparse attention partitions the keys into chunks, computes some
chunks exactly, and drops the others, which sets their masses to zero.  A
mean summary instead replaces chunk $C$ of $n$ keys by the pseudo-token with
log-mass $\log n+q^\top\mu/\sqrt d$ and value $\mu^v$, where $\mu$ and $\mu^v$
are the mean key and value.  We use the semantic chunks and query-block
layout of DHSA \citep{xionglong}: queries are processed in blocks of $b$
positions, the diagonal block is computed with the causal mask, and a sink
and local window are always exact.

\section{\method}
\label{sec:method}

\subsection{Tilted Summaries}
\label{sec:tilt}

Suppose the keys and values of a chunk are draws of a jointly Gaussian pair
$(k,v)$ with means $\mu,\mu^v$, key covariance $\Sigma$, and cross-covariance
$\Sigma_{vk}$.  For $a=q/\sqrt d$, the moment-generating function gives
\begin{align}
  \mathbb{E}\bigl[e^{a^\top k}\bigr]
  &=e^{a^\top\mu+\frac12a^\top\Sigma a},\label{eq:mgf}\\
  \frac{\mathbb{E}\bigl[e^{a^\top k}v\bigr]}{\mathbb{E}\bigl[e^{a^\top k}\bigr]}
  &=\mu^v+\Sigma_{vk}a .\label{eq:tiltv}
\end{align}
The mean summary keeps only the first term of the exponent and the first
term of the value.  The quadratic term $\frac12a^\top\Sigma a$ is the missing
mass, and $\Sigma_{vk}a$ shifts the value toward the values of keys that the
query prefers.

\method estimates these moments per chunk with rank $r$.  Centering the keys
of a chunk and taking their top-$r$ principal directions $B\in\mathbb{R}^{d\times r}$
gives coordinates $A=(K-\mathbf{1}\mu^\top)B$, diagonal variances
$\Lambda=\mathrm{diag}(A^\top A)/n$, and the projected cross-covariance
$\Gamma=(V-\mathbf{1}\mu^{v\top})^\top A/n\in\mathbb{R}^{d_v\times r}$.  With
$p=B^\top a$, the tilted summary of the chunk for query $q$ is
\begin{align}
  \hat\ell(q)&=\log n+a^\top\mu+\min\!\bigl(\tfrac12p^\top\Lambda p,\ \delta(q)\bigr),
  \label{eq:tiltl}\\
  \hat v(q)&=\Pi\bigl(\mu^v+\Gamma p\bigr),\label{eq:tiltvv}
\end{align}
where $\delta(q)=\lVert a\rVert r$ with $r=\max_j\lVert k_j-\mu\rVert$ is the
clipping level of Section~\ref{sec:clip}, and $\Pi$ projects onto the ball of
radius $r^v=\max_j\lVert v_j-\mu^v\rVert$ around $\mu^v$.  Each summary stores
$\mu$, $\mu^v$, $B$, $\Lambda$, $\Gamma$, $n$, $r$, and $r^v$, and evaluating it
costs $O(rd)$ per query, against $O(nd)$ for the exact chunk.

\subsection{Exact Outliers and Clipping}
\label{sec:clip}

Chunks are not Gaussian, and the keys that matter most are often the ones
that violate the model.  When a chunk is built, \method removes its $e$ keys
farthest from the chunk mean, keeps them as exact \emph{outlier tokens}, and
computes the summary over the remaining keys.  Outliers are attended exactly
by every query that uses the summary, at a cost of $e$ tokens per chunk.

Removing outliers also shrinks the radius $r$, which controls a bracket that
holds for any chunk: every score of the summarized keys lies within
$\lVert a\rVert r$ of $a^\top\mu$, so
\begin{equation}
  ne^{a^\top\mu}\leq Z_C\leq ne^{a^\top\mu+\lVert a\rVert r}.
  \label{eq:bracket}
\end{equation}
The lower end is the mean summary, and the tilt can only raise the estimate,
so clipping the quadratic term at $\delta(q)=\lVert a\rVert r$ keeps the
estimate inside the bracket (Proposition~\ref{prop:bracket}).  Likewise, the
true chunk value is a convex combination of the summarized values and lies
in the ball of radius $r^v$ around $\mu^v$, so the projection $\Pi$ cannot
move the estimate away from it.

\subsection{Error-Guided Hybrid Attention}
\label{sec:hybrid}

For a query block, the exact set $\mathcal{E}$ holds the sink, the local
window, the diagonal block, the refined chunks, and the outliers of all
summarized chunks; the summarized set $\mathcal{S}$ holds the remaining
chunks.  The output is
\begin{equation}
  \hat o=\frac{\sum_{j\in\mathcal E}e^{s_j}v_j+\sum_{C\in\mathcal S}
  e^{\hat\ell_C}\hat v_C}{\sum_{j\in\mathcal E}e^{s_j}+\sum_{C\in\mathcal S}
  e^{\hat\ell_C}} ,
  \label{eq:hybrid}
\end{equation}
which the kernel evaluates with one online softmax \citep{milakov2018online}:
exact tiles update the running maximum, normalizer, and accumulator as
usual, and each summary is one more term with logit $\hat\ell_C$ and value
$\hat v_C$.  A refined chunk contributes only its exact tokens and a
summarized chunk only its summary and outliers, so no key is counted twice.

Which chunks to refine is decided by the bound of
Proposition~\ref{prop:error}, which assigns each summarized chunk the cost
\begin{equation}
  \beta_C=\hat\pi_C\,\varepsilon_C
  +2R\,\frac{e^{\hat\ell_C}\bigl(e^{\delta_C}-1\bigr)}{\hat Z^{\mathrm{lo}}},
  \label{eq:priority}
\end{equation}
where $\hat\pi_C$ is the chunk's weight in Equation~\ref{eq:hybrid},
$\varepsilon_C=r^v_C+\lVert\hat v_C-\mu^v_C\rVert$ bounds the error of its value,
$\delta_C$ bounds the error of its log-mass, $R$ is the largest value norm,
and $\hat Z^{\mathrm{lo}}$ is a lower bound on the total mass.  The router
evaluates $\beta_C$ for each query block, refines chunks in decreasing order
of $\beta_C$, and stops at a token budget or once $\sum_C\beta_C$ falls below
a tolerance.  Algorithm~\ref{alg:tilt} summarizes the procedure.

\begin{algorithm}[t]
\caption{\method for one query block.}
\label{alg:tilt}
\small
\begin{algorithmic}[1]
\State $\mathcal E\gets$ sink, local window, diagonal block
\State $\mathcal S\gets$ all other causal chunks
\For{$C\in\mathcal S$} compute $\hat\ell_C,\hat v_C,\beta_C$
  (Eqs.~\ref{eq:tiltl}--\ref{eq:priority})
\EndFor
\While{budget remains \textbf{and} $\sum_{C\in\mathcal S}\beta_C>\eta$}
  \State move $\arg\max_C\beta_C$ from $\mathcal S$ to $\mathcal E$
\EndWhile
\State add the outliers of every $C\in\mathcal S$ to $\mathcal E$
\State one online softmax over $\mathcal E$ and the summaries of $\mathcal S$
\end{algorithmic}
\end{algorithm}

\subsection{Summary-Backed Eviction for Decoding}
\label{sec:evict}

During decoding, the same summaries let the cache shrink without dropping
chunks from attention.  \method tracks for each chunk how often recent
decoding steps refined it.  A chunk that has not been refined for $T$ steps
is \emph{cold}: its key--value tokens are released from GPU memory, or moved
to CPU memory, while its summary and outliers stay resident.  Cold chunks
continue to contribute through Equation~\ref{eq:hybrid}; if a later query
assigns a cold chunk a large $\beta_C$, its tokens can be reloaded, or it
remains summarized when memory is the binding constraint.  New tokens enter
an exact tail; when a chunk is completed, its summary and outliers are
computed once.  A cold chunk of $n$ tokens occupies about $(2+2r)d+2ed$
values instead of $2nd$.

\section{Analysis}
\label{sec:analysis}

\begin{proposition}[Exact tilt]
\label{prop:tilt}
If $(k,v)$ is jointly Gaussian with the moments of Section~\ref{sec:tilt},
Equations~\ref{eq:mgf} and~\ref{eq:tiltv} hold for every $a$.  Consequently,
when the summarized keys and values of a chunk are an i.i.d.\ sample of such
a pair, $ne^{a^\top\mu+\frac12a^\top\Sigma a}$ is the expected chunk mass, and
the tilted value is the ratio of the expected weighted value to the expected
mass.
\end{proposition}

\begin{proposition}[Bracket]
\label{prop:bracket}
For any chunk, Equation~\ref{eq:bracket} holds, and the clipped estimate
$\hat Z_C=e^{\hat\ell_C}$ satisfies
$|\log\hat Z_C-\log Z_C|\leq\delta_C=\lVert a\rVert r_C$.  The projected value
satisfies $\lVert\hat v_C-\bar o_C\rVert\leq\varepsilon_C\leq2r^v_C$.
\end{proposition}
\noindent
The bracket holds without any distributional assumption, and removing
outliers tightens it by reducing $r_C$.  The tilt then decides where inside the
bracket the estimate falls.

\begin{proposition}[Decomposable error]
\label{prop:error}
Let $\hat Z^{\mathrm{lo}}=\sum_{j\in\mathcal E}e^{s_j}+\sum_{C\in\mathcal S}
\hat Z_Ce^{-\delta_C}$ and $R=\max_j\lVert v_j\rVert$.  The hybrid output
satisfies
\[
  \lVert o-\hat o\rVert\leq\sum_{C\in\mathcal S}\beta_C ,
\]
with $\beta_C$ from Equation~\ref{eq:priority}.
\end{proposition}
\noindent
The bound is a sum of per-chunk terms that vanish for refined chunks, so
greedy refinement by $\beta_C$ removes the largest terms first.  It is a
worst-case bound and can be loose; \method uses it to rank chunks and as a
tolerance, while the accuracy of the estimate itself comes from the tilt.
Proofs are in Appendix~\ref{app:proofs}.

\paragraph{Cost.}
Building a summary costs $O(nd\,r)$ per chunk with a few power iterations for
the principal directions and one pass for the moments, radii, and outliers.
Evaluating all summaries for a query block costs one product of the block's
queries with the stacked directions of the chunks, $O(b\,m\,rd)$ for $m$
chunks, followed by elementwise operations.  A summary and its outliers
occupy $(2+2r+2e)d$ values, so for chunks of $n=256$ tokens with $r=4$ and
$e=2$ a cold chunk keeps about 3\% of its cache.

\begin{table*}[t]
\centering
\small
\setlength{\tabcolsep}{4.5pt}
\begin{tabular}{@{}lcccccc@{}}
\toprule
Method & LongBench$\uparrow$ & RULER-48K$\uparrow$ & NIAH-100K$\uparrow$ &
Exact (\%) & Compute (\%) & Speedup$\uparrow$ \\
\midrule
Dense FlashAttention-2 & 32.7 & 75.2 & 100.0 & 100.0 & 100.0 & $1.00\times$ \\
\midrule
Block-sparse attention & 27.9 & 43.1 & 58.0 & 12.5 & 12.5 & $\mathbf{2.05\times}$ \\
MInference & 28.4 & 64.2 & 90.0 & 12.5 & 12.5 & $1.92\times$ \\
DHSA & 31.8 & 71.5 & 99.0 & 12.5 & 12.5 & $1.74\times$ \\
Quest (prefill) & 30.9 & 68.2 & 98.0 & 12.5 & 12.5 & $1.55\times$ \\
Mean summaries & 31.2 & 69.5 & 93.0 & 12.5 & 14.0 & $1.53\times$ \\
\method & \textbf{32.4} & \textbf{74.1} & \textbf{99.4} & 12.5 & 14.8 & $1.42\times$ \\
\bottomrule
\end{tabular}
\caption{Results on Llama-3.1-8B (4-bit) at a 12.5\% exact-token budget:
LongBench, RULER at 48K tokens, and needle retrieval at 100K tokens.  Exact is
the density of exactly attended tokens, including outliers; compute is the
equivalent attention compute, which adds summary evaluation and routing
(Section~\ref{sec:setup}).
Speedup is the TTFT speedup over FlashAttention-2 on RULER-48K.  Bold marks the best sparse method in each column with
a preferred direction.}
\label{tab:main}
\end{table*}

\section{Experiments}
\label{sec:experiments}

\subsection{Setup}
\label{sec:setup}

\paragraph{Models and hardware.}
We evaluate Llama-3.1-8B-Instruct \citep{dubey2024llama} with 4-bit weights
on contexts up to 100K tokens and Qwen2.5-3B-Instruct \citep{qwen2.5} in BF16
on contexts up to 32K tokens, on a single RTX 3090 GPU with 24GB of memory at
batch size 1.

\paragraph{Configuration.}
\method uses the semantic chunks of DHSA, which average 256 tokens, query
blocks of 128 positions, summaries of rank $r=4$, and $e=2$ exact outliers
per chunk.  The main operating point is an exact-token budget of 12.5\%, and
outliers count toward this budget; summary evaluation is reported
separately as equivalent compute and included in latency.  The \emph{mean
summaries} baseline uses the same chunks, budget, and hybrid softmax with
first-order summaries and no outliers, which isolates the tilt and the
outliers.

\paragraph{Benchmarks and baselines.}
We use LongBench \citep{bai2023longbench}, RULER from 4K to 48K tokens
\citep{hsiehruler}, and needle-in-a-haystack retrieval at 100K tokens
\citep{kamradt2023needle}.  Baselines are dense FlashAttention-2
\citep{dao2024flashattention2}, block-sparse attention
\citep{hanlab2024blocksparse}, MInference \citep{jiang2024minference}, DHSA
\citep{xionglong}, and Quest applied to prefill \citep{tang2024quest}, all at
the same 12.5\% budget.  TTFT includes summary construction, routing, prefill, and
the first decoding step, and is measured at batch size 1 on RULER-48K for
Llama-3.1-8B and on RULER-32K for Qwen2.5-3B, so absolute latencies are not
comparable across the two models.  Equivalent attention compute adds the
FLOPs of summary evaluation and routing, relative to the QK and AV FLOPs of
dense attention, to the exact-token density; for \method it consists of the
12.5\% exact tokens, about 1.7\% for evaluating tilted masses and values, and
about 0.6\% for the router.  Decoding is measured on
128K-token PG19 prompts \citep{rae2020compressive} at batch size 1 with 128
generated tokens, against a full GPU cache, naive CPU offloading, InfLLM
\citep{xiao2024infllm}, and Quest.

\subsection{Main Results}
\label{sec:main}

Table~\ref{tab:main} reports results on Llama-3.1-8B.  \method is the most
accurate sparse method on all three benchmarks: it reaches 32.4 on
LongBench and 74.1 on RULER-48K, 0.3 and 1.1 points below dense attention and
0.6 and 2.6 points above DHSA, and 99.4 on needle retrieval.  Mean summaries
with the same budget fall \emph{below} DHSA on all three benchmarks, by 0.6,
2.0, and 6.0 points: a biased summary that under-weights each chunk and
absorbs its outliers is worse than dropping the chunk.  The gains cost
speed.  Evaluating summaries raises the equivalent compute from 12.5\% to
14.8\%, and with summary construction the TTFT speedup of \method is
$1.42\times$, against $1.74\times$ for DHSA and $2.05\times$ for block-sparse
attention, which is the fastest but loses 32.1 RULER-48K points.

\subsection{Length and Model Scaling}
\label{sec:scaling}

\begin{figure}[t]
\centering
\includegraphics[width=\columnwidth]{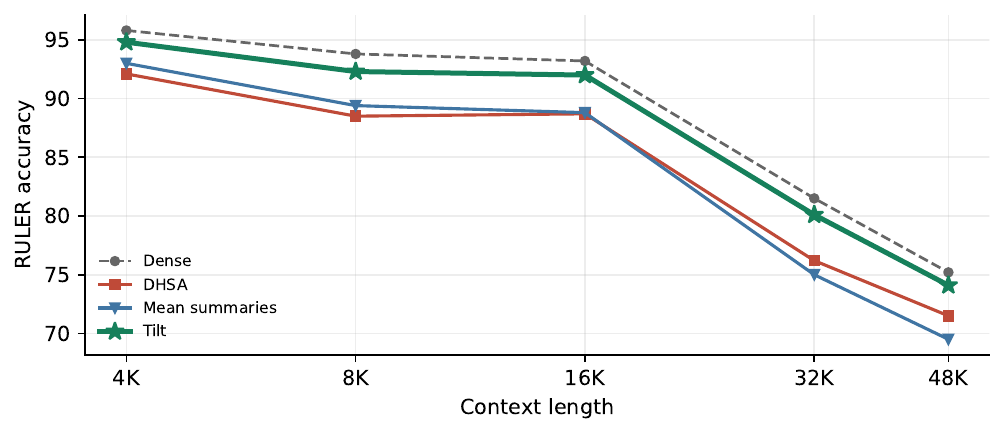}
\caption{RULER accuracy of Llama-3.1-8B from 4K to 48K tokens at a 12.5\%
exact-token budget.}
\label{fig:length}
\end{figure}

\begin{table}[t]
\centering
\small
\setlength{\tabcolsep}{3.5pt}
\begin{tabular}{@{}lccc@{}}
\toprule
Method & LongBench$\uparrow$ & RULER-32K$\uparrow$ & Speedup$\uparrow$ \\
\midrule
Dense & 26.0 & 75.0 & $1.00\times$ \\
\midrule
Block-sparse & 20.6 & 55.0 & $\mathbf{2.12\times}$ \\
MInference & 21.1 & 68.0 & $1.90\times$ \\
DHSA & 25.3 & 71.5 & $1.75\times$ \\
Mean summaries & 24.8 & 70.2 & $1.43\times$ \\
\method & \textbf{25.8} & \textbf{74.0} & $1.30\times$ \\
\bottomrule
\end{tabular}
\caption{Results on Qwen2.5-3B (BF16) at a 12.5\% exact-token budget.
Speedup is the TTFT speedup over FlashAttention-2 on RULER-32K.}
\label{tab:qwen}
\end{table}

Figure~\ref{fig:length} shows that the advantage holds at every RULER length
(values in Table~\ref{tab:length}).  \method exceeds DHSA by 2.6 to 3.9
points and stays within 1.0 to 1.5 points of dense attention from 4K to
48K tokens.  Mean summaries behave differently: they slightly improve on
DHSA up to 16K, by 0.1 to 0.9 points, but fall below it at 32K and 48K,
by 1.2 and 2.0 points, consistent with the per-chunk bias accumulating as
longer contexts contain more summarized chunks.  On Qwen2.5-3B
(Table~\ref{tab:qwen}), \method again has the best sparse accuracy, 0.5
LongBench and 2.5 RULER-32K points above DHSA and 0.2 and 1.0 points below
dense attention, at a TTFT speedup of $1.30\times$ against $1.75\times$ for
DHSA.

\subsection{Needle Retrieval and Exact Outliers}
\label{sec:niah}

Table~\ref{tab:niah} in Appendix~\ref{app:results} isolates the two
components on needle retrieval, where
a single key decides the answer.  Mean summaries retrieve 93.0\% of needles,
6.0 points below DHSA, consistent with averaging moving the needle key to
the center of its chunk.  The tilt alone recovers 4.2 of these points
(97.2), and keeping two exact outliers per chunk adds another 2.2, reaching
99.4, the best sparse result and 0.4 points above DHSA.  Outliers thus
matter most where the Gaussian model of a chunk fails.

\subsection{Summary Accuracy}
\label{sec:accuracy}

Table~\ref{tab:accuracy} measures the summaries directly on 100,000 sampled
head--query--chunk triples.  Mean summaries underestimate the chunk mass by
24\% on average, the Jensen gap of Section~\ref{sec:clip}, with a median log
error of 0.28 and a 90th-percentile error of 0.92.  The rank-4 tilt reduces
the bias to $-5\%$ and the median log error by 61\%, to 0.11, and two exact
outliers per chunk reduce them further to $-1\%$ and 0.052, with the
90th-percentile error falling from 0.92 to 0.19 and the value error from 0.34
to 0.12.  Doubling the rank and the outliers improves all four measures again,
but by smaller margins.  The tilt corrects the typical chunk, and the
outliers correct the tail.

The router, in turn, orders refinements well but not optimally
(Appendix~\ref{app:results}, Table~\ref{tab:reach}): a unit, one query
block of one query head and layer, is reachable when its worst-row relative
attention-output error can be brought to 0.10 or less within the budget.  At
the 12.5\% budget, 88.0\% of units are reachable along \method's refinement
order, against 95.0\% for an oracle that may refine any set of chunks, and the gap shrinks from 12.0 points at a
6.25\% budget to 0.8 points at 50\%.  Using the error bound of
Proposition~\ref{prop:error} as a stopping tolerance instead of a budget is
expensive: at $\eta=0.5$ the router computes 42\% of tokens exactly and runs
at $0.98\times$ the speed of dense attention, for a mean worst-row relative
attention-output error of 0.018 (Table~\ref{tab:eta}).  The bound is a conservative worst case, which is
why \method uses it to rank chunks and runs at a fixed budget.

\begin{table}[t]
\centering
\small
\setlength{\tabcolsep}{3pt}
\begin{tabular}{@{}lcccc@{}}
\toprule
& Mass & \multicolumn{2}{c}{$|\Delta\log Z|$$\downarrow$} & Value \\
\cmidrule(lr){3-4}
Summary & bias & Median & P90 & error$\downarrow$ \\
\midrule
Mean & $-24\%$ & 0.28 & 0.92 & 0.34 \\
Rank-4 tilt & $-5\%$ & 0.11 & 0.40 & 0.19 \\
Rank-4 + 2 outliers & $-1\%$ & 0.052 & 0.19 & 0.12 \\
Rank-8 + 4 outliers & $\mathbf{-0.5\%}$ & \textbf{0.034} & \textbf{0.13} & \textbf{0.09} \\
\bottomrule
\end{tabular}
\caption{Accuracy of chunk summaries on 100,000 randomly sampled
head--query--chunk triples from Llama-3.1-8B: signed bias of the estimated
chunk mass, absolute error of its logarithm, and relative error of the
chunk value.}
\label{tab:accuracy}
\end{table}

\subsection{Decoding with Summary-Backed Eviction}
\label{sec:decode-results}

\begin{table*}[t]
\centering
\small
\setlength{\tabcolsep}{5pt}
\begin{tabular}{@{}lcccccc@{}}
\toprule
Cache scheme & GPU memory & CPU transfer & PG19 PPL$\downarrow$ & LongBench$\uparrow$ &
NIAH-100K$\uparrow$ & Tokens/s$\uparrow$ \\
\midrule
Full GPU cache & OOM & 0 & -- & -- & -- & -- \\
Exact CPU offload & 7.0GB & 100\% & 8.42 & 32.7 & 100.0 & 1.3 \\
\midrule
InfLLM & 8.5GB & 28\% & 8.86 & 31.5 & 96.5 & 5.2 \\
Quest & 8.0GB & 25\% & 8.73 & 31.8 & 98.0 & 6.5 \\
\method, with reload & 9.5GB & $\approx$3.5\% & \textbf{8.50} & \textbf{32.4} & \textbf{99.4} & 10.5 \\
\method, summary-only & 8.5GB & 0 & 8.61 & 32.0 & 98.7 & \textbf{20.0} \\
\bottomrule
\end{tabular}
\caption{Decoding with Llama-3.1-8B (4-bit) on 128K-token PG19 prompts at
batch size 1 with 128 generated tokens, together with LongBench and needle
retrieval under the same cache schemes.  CPU transfer is the share of the
key--value cache transferred per decoding step; exact CPU offload is the
quality reference.  Bold marks the best approximate scheme in each column
with a preferred direction.}
\label{tab:decode}
\end{table*}

Table~\ref{tab:decode} reports decoding on 128K-token PG19 prompts
\citep{rae2020compressive}, where the full cache does not fit on the GPU, and
the quality of each cache scheme on PG19 perplexity, LongBench, and needle
retrieval.  Keeping cold chunks as summaries and reloading their tokens only
when a query assigns them a large error term transfers about 3.5\% of the
cache per step and decodes 10.5 tokens per second, $1.6\times$ faster than
Quest and $2.0\times$ faster than InfLLM, while staying closest to exact
offloading in quality: perplexity rises by 0.08 (8.50 against 8.42),
LongBench drops by 0.3 points, and needle retrieval reaches 99.4\%.  Without
reloading, no tokens are transferred and throughput reaches 20.0 tokens per
second, $3.1\times$ that of Quest, at a perplexity of 8.61 and 32.0 on
LongBench, still better than Quest (8.73, 31.8) and InfLLM (8.86, 31.5).  The
reload mode needs 1.5GB more GPU memory than Quest for its summaries and
tile cache, and summary-only mode needs as much as InfLLM.

\subsection{Ablations}
\label{sec:ablation}

\begin{table}[t]
\centering
\small
\setlength{\tabcolsep}{3pt}
\begin{tabular}{@{}lccc@{}}
\toprule
Variant & LongB.$\uparrow$ & RULER$\uparrow$ & Speedup$\uparrow$ \\
\midrule
\method ($r=4$, $e=2$) & 32.4 & 74.1 & $1.42\times$ \\
Mean summaries & 31.2 & 69.5 & $\mathbf{1.53\times}$ \\
$-$ outliers & 31.9 & 72.2 & $1.46\times$ \\
$-$ covariance & 31.7 & 71.5 & $1.50\times$ \\
Random outliers & 31.9 & 72.3 & $1.43\times$ \\
Rank 1 & 32.0 & 72.8 & $1.47\times$ \\
Rank 8 & \textbf{32.5} & \textbf{74.3} & $1.25\times$ \\
Fixed chunks & 31.8 & 71.8 & $1.46\times$ \\
\bottomrule
\end{tabular}
\caption{Ablations on Llama-3.1-8B at a 12.5\% exact-token budget, with
LongBench (LongB.) and RULER-48K.  $-$ covariance keeps mean summaries and
outliers; fixed chunks replace semantic boundaries with fixed-length
chunks.}
\label{tab:ablation}
\end{table}

Table~\ref{tab:ablation} removes one component at a time.  Both components
of the summary matter, and they are complementary: removing the covariance
tilt costs 2.6 RULER-48K points, removing the outliers 1.9, and removing both,
which gives mean summaries, 4.6.  Choosing outliers at random instead of by
distance to the mean recovers almost nothing (72.3 against 72.2 without
outliers), so the selection rule, not the extra exact tokens, carries the
gain.  Rank 1 loses 1.3 points, while rank 8 gains only 0.2 at a markedly
lower speedup ($1.25\times$), which makes rank 4 the better trade-off.
Replacing semantic chunks with fixed-length chunks costs 2.3 points,
consistent with semantic chunks having more coherent keys and therefore
tighter summaries.

\section{Related Work}

\paragraph{Dynamic sparse attention.}
MInference estimates structured patterns per head
\citep{jiang2024minference}, block-sparse attention selects fixed blocks
\citep{hanlab2024blocksparse}, SeerAttention learns a block gate
\citep{gao2024seerattention}, FlexPrefill adapts patterns and budgets to the
input \citep{lai2025flexprefill}, and XAttention scores blocks by antidiagonal
sums \citep{xu2025xattention}.  DHSA routes query blocks to content-aware
chunks under a fixed token budget \citep{xionglong}.  These methods drop
unselected keys; \method keeps every chunk in attention through a tilted
summary and uses the summaries' error bounds to choose what to compute
exactly.

\paragraph{Sparse plus approximate attention.}
Scatterbrain combines sparse attention with a low-rank random-feature
approximation of the remainder \citep{chen2021scatterbrain}, building on
kernel approximations such as Performer \citep{choromanski2021performer} and
Nystr\"omformer \citep{xiong2021nystromformer}; HyperAttention samples and
hashes to approximate attention in near-linear time
\citep{han2024hyperattention}.  \method approximates the remainder per
semantic chunk rather than globally, in closed form from the chunk's own
moments, and combines it with exact outliers in a frozen model.

\paragraph{Hierarchical and compressed attention.}
H-Transformer-1D attends to coarser summaries of distant tokens
\citep{zhu2021htransformer}, Landmark Attention trains landmark tokens that
gate retrieval of blocks \citep{mohtashami2023landmark}, Native Sparse
Attention trains a compression branch next to selection and sliding windows
\citep{yuan2025nsa}, and MoBA routes queries to blocks
\citep{lu2025moba}.  These summaries are learned or first-order and require
training; \method's tilt is second-order and training-free.

\paragraph{Cache eviction and merging.}
StreamingLLM keeps sinks and recent tokens \citep{xiao2023efficient}, H2O and
SnapKV keep heavy hitters or observation-window selections
\citep{zhang2023h2o,li2024snapkv}, Quest and InfLLM select or offload pages
and memory units \citep{tang2024quest,xiao2024infllm}, KVMerger merges similar
entries within a layer \citep{wang2024kvmerger}, and MiniCache merges them
across layers \citep{liu2024minicache}.  Merging replaces a group of entries
by a single averaged entry, which inherits the bias of a mean summary;
\method's evicted chunks keep a tilted summary and their outliers.

\section{Conclusion}

\method shows that the right summary of a skipped chunk under softmax
attention is not its average but its tilt: the covariance of the keys
restores the mass that averaging loses, the key--value cross-covariance
corrects the value, and the few outlier keys that averaging would absorb are
kept exact.  A bracket that holds for any chunk keeps the approximation safe,
a decomposable error bound decides what to compute exactly, and the same
summaries let a decoding cache release cold chunks without forgetting them.
At a fixed exact-token budget, these summaries make the remaining chunks
useful rather than harmful, raising RULER-48K accuracy by 2.6 points over
hard selection.

\section*{Limitations}

\method is most accurate when the keys of a chunk, apart from a few
outliers, vary smoothly, which semantic chunking encourages; chunks with
several distinct clusters are refined by the error-guided router.  The
low-rank moments add a summary-construction pass and per-query summary
evaluation, which currently lower the speedup relative to hard selection;
fusing summary evaluation into the sparse kernel is the most direct way to
recover it.  The error bound
guides refinement rather than certifying the output, and calibrating the
refinement tolerance against task quality is a natural next step.

\bibliography{refs}

\newpage
\appendix

\section{Proofs}
\label{app:proofs}

\paragraph{Proposition~\ref{prop:tilt}.}
For Gaussian $k$ with mean $\mu$ and covariance $\Sigma$, the
moment-generating function is $\mathbb{E}[e^{a^\top k}]=e^{a^\top\mu+\frac12a^\top
\Sigma a}$, which is Equation~\ref{eq:mgf}.  Under the tilted measure with
density proportional to $e^{a^\top k}$, completing the square shows that $k$ is
Gaussian with mean $\mu+\Sigma a$ and unchanged covariance, and $(k,v)$
remains jointly Gaussian.  The conditional mean of $v$ given $k$ is
$\mu^v+\Sigma_{vk}\Sigma^{-1}(k-\mu)$, which is unchanged by the tilt because
the tilt depends on $k$ only, so under the tilted measure
$\mathbb{E}[v]=\mu^v+\Sigma_{vk}\Sigma^{-1}\Sigma a=\mu^v+\Sigma_{vk}a$.  This
is the ratio in Equation~\ref{eq:tiltv}.  For a singular $\Sigma$, the same
argument applies on the support of $k$.  The statement about an i.i.d.\
sample follows by linearity of expectation.

\paragraph{Proposition~\ref{prop:bracket}.}
For every summarized key, $|a^\top(k_j-\mu)|\leq\lVert a\rVert\lVert k_j-\mu\rVert
\leq\lVert a\rVert r$, so $e^{a^\top\mu-\lVert a\rVert r}\leq e^{s_j}\leq
e^{a^\top\mu+\lVert a\rVert r}$.  Summing gives the upper end of
Equation~\ref{eq:bracket}; the lower end follows from Jensen's inequality,
$\frac1n\sum_je^{s_j}\geq e^{\frac1n\sum_js_j}=e^{a^\top\mu}$.  The clipped
estimate has $\log\hat Z_C-\log n-a^\top\mu\in[0,\lVert a\rVert r]$, so both
$\hat Z_C$ and $Z_C$ lie in the bracket, whose logarithmic width is
$\lVert a\rVert r$.  The chunk value $\bar o_C$ is a convex combination of
summarized values, all within $r^v$ of $\mu^v$, so $\lVert\bar o_C-\mu^v\rVert\leq
r^v$; the triangle inequality gives $\lVert\hat v_C-\bar o_C\rVert\leq
r^v+\lVert\hat v_C-\mu^v\rVert=\varepsilon_C$, and the projection ensures
$\varepsilon_C\leq2r^v$.

\paragraph{Proposition~\ref{prop:error}.}
Index the components of Equation~\ref{eq:hybrid} by $j$: the exact part,
with true and estimated mass $Z_0$ and value $x_0$, and each summarized chunk
$C$, with true mass $Z_C$, true value $\bar o_C$, estimated mass $\hat Z_C$, and
estimated value $\hat v_C$.  Let $\pi$ and $\hat\pi$ be the normalized true and
estimated masses, so $o=\sum_j\pi_jx_j$ and $\hat o=\sum_j\hat\pi_j\hat x_j$.
Then
\[
  o-\hat o=\sum_j\hat\pi_j(x_j-\hat x_j)+\sum_j(\pi_j-\hat\pi_j)x_j .
\]
The first sum is at most $\sum_C\hat\pi_C\varepsilon_C$ by
Proposition~\ref{prop:bracket}, since the exact part has no error.  For the
second, with $Z=\sum_jZ_j$ and $\hat Z=\sum_j\hat Z_j$,
\begin{align*}
  \sum_j|\pi_j-\hat\pi_j|
  &\leq\sum_j\frac{|Z_j-\hat Z_j|}{Z}+\frac{|\hat Z-Z|}{Z}\\
  &\leq\frac{2\sum_C|Z_C-\hat Z_C|}{Z},
\end{align*}
and $|Z_C-\hat Z_C|\leq\hat Z_C(e^{\delta_C}-1)$ by
Proposition~\ref{prop:bracket}, while $Z\geq\hat Z^{\mathrm{lo}}$.  Since
$\lVert x_j\rVert\leq R$, the second sum is at most
$2R\sum_C\hat Z_C(e^{\delta_C}-1)/\hat Z^{\mathrm{lo}}$.  Adding the two parts
gives $\sum_C\beta_C$.

\section{Worked Example}
\label{app:example}

The toy chunk of Figure~\ref{fig:overview} has 30 keys drawn from a
two-dimensional Gaussian and one outlier key $(2.4,2.0)$, and the query is
$q=(1.1,0.9)$; scores are $q^\top k_j$ without scaling.  The true chunk mass is
161.0.  The mean summary gives $31\,e^{q^\top\mu}=44.8$, 72\% too low.  Tilting
with the covariance of all 31 keys gives 116.5, still 28\% too low, because a
single Gaussian cannot represent both the cluster and the outlier, which
alone carries $e^{q^\top k}=84.8$, or 53\% of the mass.  Keeping
the outlier exact and tilting the other 30 keys gives $84.8+76.4=161.1$,
within 0.1\% of the true mass; the true mass of those 30 keys is 76.2, and
their mean summary alone would give 37.8.  Removing the outlier also reduces
the radius of the summarized keys and thus the width of the bracket in
Equation~\ref{eq:bracket}.

\section{Additional Results}
\label{app:results}

This section collects the values behind the figures and analyses of
Section~\ref{sec:experiments}.  Table~\ref{tab:length} lists the RULER
accuracies plotted in Figure~\ref{fig:length}: \method leads DHSA at every
length, while mean summaries fall below DHSA from 32K on.  Table~\ref{tab:niah}
separates the two components of \method on needle retrieval at 100K tokens:
the tilt raises mean summaries from 93.0 to 97.2, and exact outliers raise
the result to 99.4 (Section~\ref{sec:niah}).  Table~\ref{tab:reach} compares
the refinement order of the router with an oracle, and Table~\ref{tab:eta}
reports error-budgeted refinement, both discussed in
Section~\ref{sec:accuracy}.

\begin{table}[t]
\centering
\small
\setlength{\tabcolsep}{4pt}
\begin{tabular}{@{}lccccc@{}}
\toprule
Method & 4K & 8K & 16K & 32K & 48K \\
\midrule
Dense & 95.8 & 93.8 & 93.2 & 81.5 & 75.2 \\
DHSA & 92.1 & 88.5 & 88.7 & 76.2 & 71.5 \\
Mean summaries & 93.0 & 89.4 & 88.8 & 75.0 & 69.5 \\
\method & \textbf{94.8} & \textbf{92.3} & \textbf{92.0} & \textbf{80.1} & \textbf{74.1} \\
\bottomrule
\end{tabular}
\caption{RULER accuracy of Llama-3.1-8B by context length, the values behind
Figure~\ref{fig:length}.  Bold marks the best sparse method.}
\label{tab:length}
\end{table}

\begin{table}[t]
\centering
\small
\begin{tabular}{@{}lc@{}}
\toprule
Method & NIAH-100K$\uparrow$ \\
\midrule
Dense & 100.0 \\
DHSA & 99.0 \\
Mean summaries & 93.0 \\
\method without exact outliers & 97.2 \\
\method & \textbf{99.4} \\
\bottomrule
\end{tabular}
\caption{Needle retrieval on Llama-3.1-8B at 100K tokens, macro-averaged over
needle depths and positions.}
\label{tab:niah}
\end{table}

\begin{table}[t]
\centering
\small
\setlength{\tabcolsep}{3.5pt}
\begin{tabular}{@{}rccc@{}}
\toprule
Exact budget & Oracle & \method path & Path loss \\
\midrule
6.25\% & 85.0 & 73.0 & 12.0 \\
12.5\% & 95.0 & 88.0 & 7.0 \\
25\% & 99.0 & 96.0 & 3.0 \\
50\% & 100.0 & 99.2 & 0.8 \\
\bottomrule
\end{tabular}
\caption{Reachability: the percentage of units (prompt, layer, query head,
and 128-token query block) whose worst-row relative attention-output error
can be reduced to at most 0.10 within each exact-token budget.  The oracle may
refine any set of chunks; the \method path refines chunks in decreasing
order of $\beta_C$.}
\label{tab:reach}
\end{table}

\begin{table}[t]
\centering
\small
\setlength{\tabcolsep}{4pt}
\begin{tabular}{@{}cccc@{}}
\toprule
$\eta$ & Exact density & True rel.\ error & Speedup \\
\midrule
0.50 & 42\% & 0.018 & $0.98\times$ \\
0.20 & 69\% & 0.008 & $0.75\times$ \\
0.10 & 88\% & 0.004 & $0.61\times$ \\
\bottomrule
\end{tabular}
\caption{Error-budgeted refinement: the router refines until the bound of
Proposition~\ref{prop:error} falls below $\eta$.  True relative error is the
worst-row relative attention-output error of each unit, averaged over units
with equal weight per prompt.}
\label{tab:eta}
\end{table}

\section{Summary Construction and Storage}
\label{app:build}

For each completed chunk and key--value head, \method computes the mean key,
selects the $e$ keys with the largest distance to it as outliers, and
recomputes the mean key and mean value over the remaining $n$ keys.  The top
$r$ principal directions $B$ of the centered keys are obtained with a few
steps of subspace iteration, starting from the directions of the previous
chunk; the coordinates $A$, variances $\Lambda$, cross-covariance $\Gamma$, and
radii $r$ and $r^v$ follow in one pass.  Summaries of all chunks are stored
contiguously per head as $\mu$, $\mu^v$, $B$, $\Lambda$, $\Gamma$, $\log n$, $r$, and
$r^v$, and outliers as ordinary key--value tokens with their positions.  Under
grouped-query attention, summaries are shared by the query heads of a group,
and each query head evaluates them with its own queries.  In the kernel, the
products $p=B^\top a$ for all chunks are one matrix multiplication per query
block, and the tilted logit and value of each chunk are formed in registers
before the online-softmax update.

\end{document}